\documentclass[final,5p,times,twocolumn]{elsarticle}

\usepackage{amsmath,amsfonts,amssymb,bm}
\usepackage{array}
\usepackage{graphicx}
\usepackage{xcolor}
\usepackage{soul}
\usepackage{booktabs}
\usepackage{multirow}
\usepackage{url}
\usepackage{algorithm}
\usepackage{algorithmic}
\usepackage{adjustbox}
\usepackage[breaklinks=true]{hyperref}

\journal{Information Fusion}

\begin{document}
\begin{frontmatter}

\title{DCC-WM: Demasking Causal Construction for Image-Guided Action Planning in Medical Robotics}

\author[1,2,3]{Zhizhong Fu}
\author[4]{Zhaoyang Jiang}
\author[1,2,3]{Jiajia Qu}
\author[3]{Yudong Lin}
\author[6]{Songlun Li}
\author[7,1,2,3]{Wei Zhou}
\author[1,2,3]{Xiaorong Ding}
\author[1,2,3]{Yifan Chen\corref{cor1}}

\cortext[cor1]{Corresponding author: Yifan Chen (yifan.chen@uestc.edu.cn).}

\affiliation[1]{organization={Clinical Hospital of Chengdu Brain Science Institute, MOE Key Lab for Neuroinformation, University of Electronic Science and Technology of China},
            city={Chengdu},
            postcode={611731},
            country={China}}
\affiliation[7]{organization={Huzhou Materniy and Child Health Care Hospial Affiliated to Huzhou College},
            city={Huzhou},
            postcode={313000},
            country={China}}

\affiliation[2]{organization={School of Life Science and Technology, and with the Brain-Computer Interface \& Brain-Inspired Intelligence Key Laboratory of Sichuan Province},
            city={Chengdu},
            postcode={611731},
            country={China}}            
\affiliation[3]{organization={School of Life Science and Technology, University of Electronic Science and Technology of China},
            city={Chengdu},
            postcode={611731},
            country={China}}   
            
\affiliation[4]{organization={School of Health and Wellbeing, University of Glasgow},
            city={Glasgow},
            postcode={G12 8TB},
            country={United Kingdom}}

\affiliation[6]{organization={Sichuan University – Pittsburgh Institute},
            city={Chengdu},
            postcode={611731},
            country={China}}

\begin{abstract}
The effect of an action on task progress depends heavily on the conditions under which it is executed. 
Rather than treating unfavorable conditions as fixed constraints, we propose Demasking Causal Construction (DCC), a framework that actively reshapes execution conditions through preparatory actions to unlock the causal efficacy of subsequent target actions. 
To plan this process, DCC employs an action-conditioned world model that forecasts complete preparation-and-execution trajectories. 
Through paired comparisons against fixed subsequent actions and a no-execution baseline, the framework isolates the direct contribution of preparation from its downstream leverage on target action effectiveness. 
Under equal step or time budgets, DCC jointly optimizes preparation sequences and conditional execution policies, evaluating them directly against immediate execution. 
At runtime, a stage controller integrates observations, inferred action effects, and global constraints to govern the transition from preparation to execution—forming a closed loop of Active Causal Construction, verification, and timely commitment. 
By grounding planning in reachable interaction conditions, DCC moves beyond deciding \emph{what} to do to determining \emph{how} to make each action effective, yielding interpretable plans under practical constraints. 
On the PushT H1 and H2 benchmarks, DCC achieves success rates of $83.33\%$ and $78.79\%$, respectively, surpassing the strongest external baselines by $10.41$ and $3.03$ percentage points. 
Furthermore, in offline evaluations on real-world Grasp--Lift--Touch (GLT) trajectories, DCC reduces the normalized mean absolute error of action targets by $51.6\%$, $71.4\%$, and $68.2\%$ at horizons of $1.2\,\mathrm{s}$, $4\,\mathrm{s}$, and $6\,\mathrm{s}$, respectively, relative to the best external baseline at each horizon.
\end{abstract}

\end{frontmatter}

\section{Introduction}
\label{sec:introduction}

In a world model, the outcome of an action depends as much on the conditions at execution as on the action itself. 
The same push, for instance, can yield markedly different trajectories depending on the contact point, orientation, or support configuration. 
Repositioning the pusher to the proper side may not immediately close the distance to the goal, yet it establishes the geometry required for the next push to succeed. 
Such preparatory moves derive their value from reshaping the conditions for subsequent actions rather than from immediate task progress. 
Consequently, an effective decision maker must determine not only \emph{which} action to execute, but also \emph{how} to construct the conditions that make it effective.

Action-conditioned world models provide a natural foundation for predicting these outcomes. 
Recent advances—spanning PlaNet, DINO-WM, JEPA-WMs, LeWorldModel, and DDP-WM—have steadily improved latent dynamics modeling, visual feature prediction, training stability, and computational efficiency~\cite{hafner2019planet,zhou2024dinowm,terver2025jepawm,maes2026lewm,yin2026ddpwm}. 
In parallel, methods such as PRISM, GRASP, and classical task and motion planning leverage action priors, trajectory optimization, or hierarchical decomposition to generate long-horizon and preparatory behaviors~\cite{wang2026prism,psenka2026grasp,kaelbling2011tamp}. 
Nevertheless, judging a plan solely by its final score obscures a critical distinction: whether the improvement stems directly from the preparatory steps themselves, or from the amplified causal effect of subsequent actions operating under transformed interaction conditions.

To formalize this distinction, we draw on structural causal models and causal abstraction~\cite{pearl2009causality,rubenstein2017consistency}. 
We distill complex background factors into an abstract context $E$, while retaining the subsequent action $X$, the essential pre-execution state $Z$, and the task outcome $Y$. 
The resulting core causal graph, indexed by $E$, takes the form
\begin{equation}
    E = \phi(S),
    \qquad
    Y = f_E(X,Z,U_Y),
    \label{eq:contextual_causal_framework}
\end{equation}
where $S$ is the environmental state, $\phi$ denotes the context abstraction, and $U_Y$ captures exogenous factors. 
The context-dependent mechanism $f_E$ makes explicit how background factors modulate action effects: even when the underlying causal graph structure remains fixed, the system's response to $X$ can shift substantially across contexts. 
We refer to the process of using preparatory actions to reshape interaction conditions and unlock a suppressed action effect as \emph{Demasking Causal Construction} (DCC).

Building on this formulation, we introduce DCC-WM,
a planning algorithm based on an action-conditioned
world model that divides a task into preparation
and execution stages.
A preparation sequence $P$ induces a new interaction
context through multistep state evolution:
\begin{equation}
    S_{\tau}
    = F^{(h)}(S_t,P,U_{t:\tau}),
    \qquad
    E_{\tau} = \phi(S_{\tau}),
    \label{eq:reachable_context_construction}
\end{equation}
where $h=|P|$ is the preparation horizon,
$\tau=t+h$ denotes the end of preparation,
$F^{(h)}$ represents the $h$-step state transition,
and $U_{t:\tau}$ denotes exogenous factors
during preparation.
Evaluating a fixed set of subsequent actions across preparation, reference, and no-execution branches, DCC-WM isolates how preparation alters downstream action efficacy. 
Under shared state, resource, and deadline constraints, it jointly searches over preparation paths and conditional execution policies, benchmarking them directly against immediate execution. 
At runtime, online feedback governs whether to continue preparing or commit to execution.

Our main contributions are summarized as follows:
\begin{enumerate}
    \item \textbf{A context-indexed causal construction framework.}
    By abstracting complex background factors into a context $E$ governing the local causal relations among action $X$, essential state $Z$, and outcome $Y$, we recast long-horizon planning as the Active Causal Construction of favorable contexts that modulate action efficacy.

    \item \textbf{DCC-WM, a world-model planning algorithm.}
    We integrate Paired Effect Assessment under fixed subsequent actions, constrained search over preparation sequences, and conditional execution optimization to jointly plan preparation and execution within equal time and process budgets.

    \item \textbf{Empirical validation across online and offline benchmarks.}
    On the PushT H1 and H2 task sets, DCC-WM achieves success rates of $83.33\%$ and $78.79\%$, surpassing the strongest external baselines by $10.41$ and $3.03$ percentage points, respectively. 
    In offline evaluations on real-world GLT trajectories, it reduces the normalized mean absolute error of action targets by $51.6\%$, $71.4\%$, and $68.2\%$ at horizons of $1.2\,\mathrm{s}$, $4\,\mathrm{s}$, and $6\,\mathrm{s}$, respectively, relative to the best external baseline at each horizon.
\end{enumerate}
The remainder of this paper is organized as follows.
Section~\ref{sec:related_work} reviews related work on world models, action planning, causal abstraction, and task preparation.
Section~\ref{sec:method} presents DCC-WM and explains how it constructs favorable interaction conditions, verifies action effects through feedback, and decides when to execute.
Section~\ref{sec:experiments} reports the experimental results on PushT, GLT, and SonoGym.
Section~\ref{sec:conclusion} summarizes the main findings, discusses limitations, and outlines future work.
Appendices~\ref{app:task_definitions} and~\ref{sec:supplement} provide implementation details and supplementary analyses.

\section{Related Work}
\label{sec:related_work}

\subsection{Action-conditioned World Models}

Action-conditioned world models support visual planning and control by predicting how the environment evolves under control inputs.
PlaNet learns latent dynamics with deterministic and stochastic transitions and solves visual control tasks by optimizing action sequences online~\cite{hafner2019planet}.
DINO-WM uses pretrained DINOv2 features to predict future representations and plans for visual goals by minimizing feature distances~\cite{zhou2024dinowm}.
The study of JEPA-WMs systematically examines how model architecture, training objectives, and planning methods affect performance on physical tasks, highlighting the need to design the predictive model and planning procedure jointly~\cite{terver2025jepawm}.

Subsequent work has focused on training stability and computational efficiency.
LeWorldModel combines next-step representation prediction with Gaussian regularization for end-to-end joint-embedding prediction~\cite{maes2026lewm}.
DDP-WM separates the main interaction dynamics from background updates to reduce the computational cost of dense prediction~\cite{yin2026ddpwm}.
These methods improve predictive representations and inference efficiency.
Building on these advances, DCC uses predicted trajectories to assess how preparation changes interaction conditions to make subsequent actions more effective.

\subsection{Action planning with world models}

Planning with a world model requires integrating candidate generation, trajectory evaluation, and execution feedback.
PlaNet and DINO-WM sample or optimize action sequences to find high-return plans among predicted trajectories~\cite{hafner2019planet,zhou2024dinowm}.
To improve search efficiency in high-dimensional action spaces, PRISM learns a goal-conditioned action prior from frozen world model representations to guide sampling~\cite{wang2026prism}.
GRASP introduces virtual states as optimization variables and combines soft dynamics constraints with stochastic exploration to improve the efficiency of long-horizon optimization in differentiable world models~\cite{psenka2026grasp}.

Long-horizon planning can implicitly produce preparatory behaviors such as detours and repositioning.
However, it is difficult to separate the direct contribution of preparation from the enhanced effect of subsequent actions.
DCC explicitly quantifies the gain that preparation confers on subsequent actions through Paired Effect Assessment with fixed actions and control comparisons.
It can be combined with action priors and trajectory optimization.

\subsection{Causal abstraction and context-dependent effects}

Structural causal models describe interventions and outcomes through generative mechanisms, providing a formal basis for distinguishing associations from causal effects~\cite{pearl2009causality}.
For complex, high-dimensional systems, Rubenstein et al.\ studied causal consistency between structural equation models at different levels of granularity~\cite{rubenstein2017consistency}.
Causal representation learning explores how to extract high-level variables suitable for causal reasoning from low-level observations~\cite{scholkopf2021causal}.

Dependencies among variables are often context-specific.
The notion of context-specific independence introduced by Boutilier et al.\ shows that some independence relations hold only under particular variable assignments.
A single global graph may therefore fail to display all local regularities directly~\cite{boutilier1996context}.
Physical interactions likewise depend on contact configurations, relative geometry, and past states.
DCC thus abstracts complex background factors into a context index $E$ and constructs a core causal graph $\mathcal{G}_E$ around the action $X$, the essential state $Z$, and the outcome $Y$.
Preparatory actions actively change $E$ to modulate the effect of $X \rightarrow Y$.
The validity of both the abstraction and the effect estimates still depends on the sufficiency of the retained variables and the predictive accuracy of the world model.

\subsection{Task preparation, action affordances, and temporal abstraction}

Creating favorable conditions for subsequent operations is central to task and motion planning.
Kaelbling and Lozano-P{\'e}rez combine task hierarchies with continuous geometric planning, using hierarchical solution methods and state feedback to handle complex manipulation sequences~\cite{kaelbling2011tamp}.
Where2Act predicts local interaction points, action trajectories, and success probabilities from visual observations to characterize the relationship between geometry and action feasibility~\cite{mo2021where2act}.

Temporal abstraction provides a unified view of multistep decision-making.
The options framework organizes behavior across timescales through initiation sets, internal policies, and termination conditions~\cite{sutton1999options}.
DCC also switches between preparation and execution.
It uses the effects of subsequent actions and process constraints to decide whether to accept preparation, and dynamically chooses whether to continue preparing or execute based on the cumulative budget and online feedback.

\section{Method}
\label{sec:method}

\begin{figure*}[t]
\centering
\IfFileExists{figures/Framework.png}{%
  \includegraphics[width=.96\textwidth]{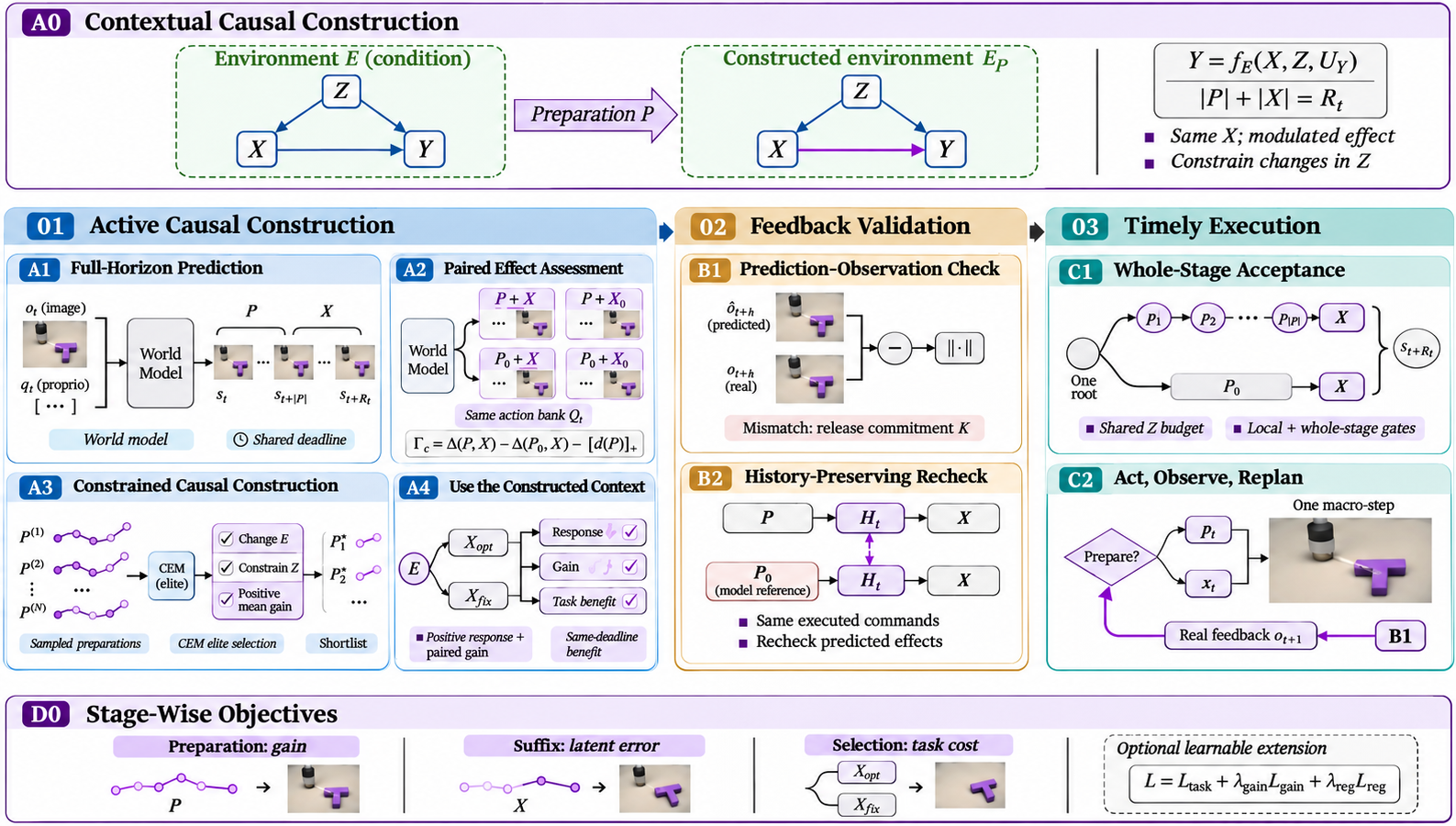}%
}{}
\caption{Flowchart of the algorithm.}
\label{fig:Framework}
\end{figure*}

Demasking Causal Construction (DCC) approaches control through Active Causal Construction, Feedback Validation, and timely execution. 
When an action has little effect in the current situation, the bottleneck is often that the surrounding conditions have not yet been set up to support it. 
Rather than forcing execution immediately, DCC uses preparatory moves to reshape the interaction context so that subsequent actions carry greater causal weight. 
An action-conditioned world model forecasts complete preparation-and-execution rollouts, paired effect comparisons test whether preparation genuinely amplifies downstream action responses, and a feedback controller uses actual observations to decide whether to continue preparing, retain the current plan, or replan. 
Fig.~\ref{fig:Framework} illustrates the overall workflow.

\subsection{Contextual Causal Construction}
\label{sec:method_formulation}

At macro-step $t$, the agent observes $o_t = (I_t, s_t)$, combining an image $I_t$ with proprioceptive state $s_t$, toward a goal observation $o_g$. 
Over a task horizon of $H$ macro-steps with $R_t$ steps remaining, each candidate plan splits into a preparation prefix $P$ and an execution suffix $X$ satisfying
\begin{equation}
    |P| + |X| = R_t.
    \label{eq:dcc_deadline}
\end{equation}
Because preparation consumes steps that would otherwise go to execution, candidates are compared at a common deadline.

To keep causal reasoning tractable under entangled background dynamics, we summarize task-external factors and their joint configurations into a composite context $E$, while explicitly retaining the subsequent action $X$, the essential pre-execution state $Z$, and the outcome $Y$:
\begin{equation}
    E = \phi(S), \qquad
    Z = \psi(S), \qquad
    Y = f_E(X, Z, U_Y).
    \label{eq:dcc_core}
\end{equation}
Here, $S$ is the full environment state, $\phi$ and $\psi$ extract the context and essential state, and $U_Y$ captures remaining exogenous factors. 
In this graph, $X \rightarrow Y$ and $Z \rightarrow Y$ represent direct influences, while the context-indexed mechanism $f_E$ encodes how background conditions modulate action efficacy.

This abstraction shifts planning from selecting actions in isolation to constructing contexts in which actions work. 
Executing a preparation sequence $P$ of length $h = |P|$ drives the system to
\begin{equation}
    S_{t+h} = F^{(h)}(S_t, P, U_{t:t+h}), \qquad
    E_P = \phi(S_{t+h}),
    \label{eq:dcc_reachable_e}
\end{equation}
where $F^{(h)}$ is the $h$-step state transition and $U_{t:t+h}$ denotes disturbances over the interval. 
Searching directly over physically executable prefixes $P$ induces $E_P$ through rollout dynamics; because altering $E$ can also shift $Z$, evaluating effect changes requires keeping $Z$ within bounds. 
Task-specific definitions of $E$, $Z$, and state readouts for PushT and GLT appear in ~\ref{app:task_definitions}.

\subsection{Active Causal Construction}
\label{sec:method_preparation}

\subsubsection{Full-Horizon Prediction}

Planning relies on a frozen action-conditioned world model. 
Given $o_t$ and a full action sequence $A$, the model rolls out a trajectory $\widehat{\mathcal{T}}_t(A)$, and candidate search uses the terminal latent error relative to $o_g$:
\begin{equation}
    \widehat C_t(A)
    =
    \operatorname{MSE}(\hat z^{\,v}_{\mathrm{end}}, z_g^v)
    + \alpha\,
    \operatorname{MSE}(\hat z^{\,s}_{\mathrm{end}}, z_g^s).
    \label{eq:dcc_latent_cost}
\end{equation}
Here, $\hat z^{\,v}_{\mathrm{end}}$ and $\hat z^{\,s}_{\mathrm{end}}$ are the predicted terminal visual and proprioceptive latents, $(z_g^v, z_g^s)$ are the goal latents, and $\alpha$ balances the proprioceptive term.

Alongside this search objective, we read out task-level errors from predicted trajectories to evaluate action effects and rank final candidates. 
Following~\ref{app:task_definitions}, $\hat\ell_t(P\oplus X)$ denotes the core task error of $P$ followed by $X$, and $\widehat J_t(\cdot)$ denotes the full task error.

\subsubsection{Paired Effect Assessment}

Terminal error alone seldom tells us whether preparation helped directly or amplified the leverage of subsequent actions. 
We therefore compare paired rollouts under fixed execution candidates.

We first assemble an execution set $\mathcal{Q}_t = \{X^{(1)}, \ldots, X^{(K)}\}$ from the current direct-execution plan and its elite neighbors, holding $\mathcal{Q}_t$ fixed across all preparation candidates in a round. 
Pairing each candidate $P$ with an equal-length reference preparation $P_0$ and a no-execution baseline $X_0$ yields four aligned branches sharing the same deadline:
\begin{equation}
    P \oplus X, \quad
    P \oplus X_0, \quad
    P_0 \oplus X, \quad
    P_0 \oplus X_0,
    \label{eq:dcc_four_branches}
\end{equation}
where $\oplus$ denotes concatenation. 
Writing $\hat\ell_t(P, X) = \hat\ell_t(P \oplus X)$, the goal response to $X$ after $P$ is
\begin{equation}
    \widehat\Delta_t(P, X)
    =
    \hat\ell_t(P, X_0) - \hat\ell_t(P, X),
    \label{eq:dcc_response}
\end{equation}
so positive values indicate error reduction beyond idling. 
Comparing this response against the reference branch gives the paired response gain:
\begin{equation}
    \widehat\Gamma_t(P, X)
    =
    \widehat\Delta_t(P, X) - \widehat\Delta_t(P_0, X).
    \label{eq:dcc_double_contrast}
\end{equation}

One subtle failure mode remains: if $P$ degrades the no-execution branch, $X$ can look artificially strong simply by undoing that damage. 
Measuring the no-execution deterioration
\begin{equation}
    \hat d_t(P)
    =
    \hat\ell_t(P, X_0) - \hat\ell_t(P_0, X_0),
\end{equation}
we penalize only its positive part to obtain the conservative paired gain:
\begin{equation}
    \begin{aligned}
        \widehat\Gamma_t^{\,c}(P, X)
            &= \widehat\Gamma_t(P, X) - [\hat d_t(P)]_+,\\
        [a]_+ &= \max(a, 0).
    \end{aligned}
    \label{eq:dcc_conservative_gain}
\end{equation}
Averaging across $\mathcal{Q}_t$,
\begin{equation}
    \overline\Gamma_t^{\,c}(P; \mathcal{Q}_t)
    =
    \frac{1}{K} \sum_{k=1}^{K} \widehat\Gamma_t^{\,c}(P, X^{(k)}),
    \label{eq:dcc_bank_gain}
\end{equation}
preserves preparatory sequences that meaningfully strengthen downstream action effects without requiring immediate progress toward the goal.

\subsubsection{Constrained Causal Construction}

Candidate prefixes are screened for validity, context shift, essential-state preservation, and paired gain:
\begin{equation}
    \begin{aligned}
        \mathcal{A}_{\mathrm{prep}}(P)
            &= \mathcal{V}(P) \land \mathcal{C}_E(P, P_0)\\
            &\quad \land \mathcal{C}_Z(P, P_0)\\
            &\quad \land \left[\overline\Gamma_t^{\,c}(P; \mathcal{Q}_t) > \epsilon_\Gamma\right],
    \end{aligned}
    \label{eq:dcc_preparation_gate}
\end{equation}
where $\mathcal{V}(P)$ enforces valid readouts and finite predictions, $\mathcal{C}_E(P, P_0)$ tests for meaningful context change, $\mathcal{C}_Z(P, P_0)$ bounds shifts in $Z$, and $\epsilon_\Gamma$ sets the gain floor (see ~\ref{app:task_definitions} for task-specific bounds and thresholds).

We optimize $P$ with the continuous cross-entropy method (CEM), initializing from random samples, the current prefix, the reference preparation, and task priors, while keeping multiple elite groups and a variance floor. 
Shortlisted prefixes that satisfy Eq.~\eqref{eq:dcc_preparation_gate} are ranked by terminal performance before conditional suffix optimization.

\subsubsection{Use the Constructed Context}

Because $\mathcal{Q}_t$ only gauges broad utility, each shortlisted prefix $P$ is paired with a suffix $X$ refined against Eq.~\eqref{eq:dcc_latent_cost} over $P \oplus X$, and the resulting candidates are re-scored alongside the CEM mean, elites, and $\mathcal{Q}_t$. 
Retaining both the conditionally optimized suffix $X_P^{\mathrm{opt}}$ and the best fixed suffix $X_P^{\mathrm{fix}}$, we require the selected pair to clear both effect thresholds:
\begin{equation}
    \widehat\Delta_t(P, X) > \epsilon_\Delta,
    \qquad
    \widehat\Gamma_t^{\,c}(P, X) > \epsilon_\Gamma,
    \label{eq:dcc_selected_action_gate}
\end{equation}
with $\epsilon_\Delta$ denoting the minimum response margin.

We also penalize preparation displacement to form the overall preparation score $\widehat J_t^{\,P}(P, X)$ (~\ref{app:task_definitions}), requiring the pair to beat the current reference plan $A_t^{\mathrm{ref}}$ at the same deadline:
\begin{align}
    \widehat J_t^{\,P}(P, X)
    &<
    \widehat J_t(A_t^{\mathrm{ref}})
- \delta\!\left(\widehat J_t(A_t^{\mathrm{ref}})\right),
    \label{eq:dcc_terminal_gate}\\
    \hat\ell_t(P \oplus X)
    &\le
    \hat\ell_t(A_t^{\mathrm{ref}}) + \epsilon_T,
\end{align}
where $\delta(J) = \delta_{\mathrm{abs}} + \delta_{\mathrm{rel}}\max(J, 0)$ sets the required margin and $\epsilon_T$ allows bounded core-error slack. 
Among passing pairs, we select the one minimizing $\widehat J_t^{\,P}(P, X)$.

\subsection{Feedback Validation}
\label{sec:method_feedback}

\subsubsection{Prediction–Observation Check}

Once a preparation plan is accepted, the controller advances one macro-step at a time under an execution commitment
\begin{equation}
    \mathcal{K}
    =
    (o_s, R_s, P, \mathcal{H}_t, X_{\mathrm{inc}}, \hat\eta_t),
    \label{eq:dcc_contract}
\end{equation}
recording the stage-start observation $o_s$ and remaining horizon $R_s$, cumulative preparation $P$, post-preparation action history $\mathcal{H}_t$, remaining suffix $X_{\mathrm{inc}}$, and prior target state $\hat\eta_t$.

On observing $o_t$, we first test component-wise agreement between the readout $\eta(o_t)$ and $\hat\eta_t$:
\begin{equation}
    |\eta(o_t) - \hat\eta_t|_{\mathrm{comp}} \le \boldsymbol\epsilon_{\mathrm{fb}},
    \label{eq:dcc_feedback_check}
\end{equation}
with threshold vector $\boldsymbol\epsilon_{\mathrm{fb}}$. 
Invalid readouts, large discrepancies, or horizon--suffix mismatches trigger replanning from $o_t$ after discarding $\mathcal{K}$.

\subsubsection{History-Preserving Recheck}

State agreement alone does not guarantee that the retained suffix still pays off. 
When the consistency check passes, the controller rolls back to $o_s$ and re-evaluates
\begin{equation}
    P \oplus \mathcal{H}_t \oplus X, \qquad
    P_0 \oplus \mathcal{H}_t \oplus X,
    \label{eq:dcc_history_pair}
\end{equation}
together with their $X_0$-substituted baselines, holding $\mathcal{H}_t$ fixed while varying only the prefix and remaining suffix. 
The commitment survives only if the recomputed stage-start metrics satisfy
\begin{equation}
    \begin{aligned}
        \widehat\Delta_s(P, \mathcal{H}_t, X) &> \epsilon_\Delta,\\
        \widehat\Gamma_s^{\,c}(P, \mathcal{H}_t, X) &> \epsilon_\Gamma,
    \end{aligned}
    \label{eq:dcc_contract_recheck}
\end{equation}
and $X$ still beats no-execution from the current observation.

\subsection{Timely Execution}
\label{sec:method_execution}

\subsubsection{Whole-Stage Acceptance}

Because building a context often spans multiple steps, appending a macro-step $p_h$ to $P_{1:h} = p_1 \oplus \cdots \oplus p_h$ triggers a reassessment from $o_s$ against $P_{0,1:h}$ under the shared deadline
\begin{equation}
    |P_{1:h}| + |X| = R_s.
    \label{eq:dcc_whole_stage}
\end{equation}

Acceptance combines local checks at $o_t$ with stage-level checks at $o_s$—covering context shift, constraints on $Z$, suffix gains, and net advantage over direct execution—while verifying endpoint drift and motion limits against the stage's fixed reference so tolerances do not reset every step. 
If a commitment is already active, extending preparation must also clear a stricter benefit bar.

\subsubsection{Act, Observe, Replan}

When preparation passes all checks, the controller executes the next preparatory step and updates $\mathcal{K}$; otherwise, it turns to execution. 
If a valid commitment exists, it prioritizes a suffix that clears both current and stage-level rechecks, replacing $X_{\mathrm{inc}}$ only when a newly optimized suffix passes rechecking, respects the core-error bound, and beats the switching margin. 
Without a valid commitment, it falls back to direct execution from $o_t$.

At every macro-step—whether preparing or executing—only one step is committed before reading $o_{t+1}$, updating $\hat\eta_{t+1}$, and (during execution) appending to $\mathcal{H}_t$ while trimming the remaining suffix.

\subsection{Optimization objectives}
Rather than collapsing planning into a single scalar loss, DCC-WM aligns each stage with its role: $\widehat\Gamma_t^{\,c}$ guides preparation, $\widehat C_t(P \oplus X)$ refines the suffix, and $\widehat J_t^{\,P}(P, X)$ ranks final candidates alongside the gates in Eq.~\eqref{eq:dcc_selected_action_gate} and the reference margin $\widehat J_t(A_t^{\mathrm{ref}})$.

When training learnable modules—such as a context encoder, policy prior, or residual action head—we use
\begin{equation}
    \begin{aligned}
        \mathcal{L}_{\mathrm{DCC}} &= \mathcal{L}_{\mathrm{task}}(P \oplus X)\\
            &\quad + \lambda_{\mathrm{gain}}\, \mathcal{L}_{\mathrm{gain}}(P, X)\\
            &\quad + \lambda_{\mathrm{reg}}\, \mathcal{L}_{\mathrm{reg}}(P, X),
    \end{aligned}
    \label{eq:dcc_total_loss}
\end{equation}
where $\mathcal{L}_{\mathrm{task}}(P \oplus X)$ anchors terminal task error (e.g., $\widehat J_t$ or $\widehat C_t$),
\begin{equation}
    \begin{aligned}
        \mathcal{L}_{\mathrm{gain}}(P, X)
            &= \max\!\left(0,\, \epsilon_\Gamma - \widehat\Gamma_t^{\,c}(P, X)\right)\\
            &\quad + \gamma\,\max\!\left(0,\, \epsilon_\Delta - \widehat\Delta_t(P, X)\right)
    \end{aligned}
    \label{eq:dcc_gain_loss}
\end{equation}
acts as a hinge objective encouraging causal leverage beyond immediate goal reduction, and $\mathcal{L}_{\mathrm{reg}}(P, X)$ bounds perturbations to $Z$ and smoothness with nonnegative weights $(\lambda_{\mathrm{gain}}, \lambda_{\mathrm{reg}}, \gamma)$.

\begin{algorithm}[t]
\caption{DCC-WM: planning and control with Active Causal Construction, Feedback Validation, and timely execution}
\label{alg:dcc}
\small
\begin{algorithmic}[1]
\REQUIRE Frozen world model $W$, initial observation $o_0$, goal $o_g$, macro-step horizon $H$, query budget $B$, preparation limit $N_P$
\ENSURE Executed action sequence $\mathcal{A}$
\STATE Initialize trajectory $\mathcal{A}\gets\varnothing$, commitment $\mathcal{K}\gets\varnothing$, stage record $\mathcal{M}\gets\varnothing$, and preparation count $n_P\gets 0$
\FOR{$t=0,\ldots,H-1$}
    \STATE $R_t\gets H-t$; read context and state from $o_t$; verify $\mathcal{K}$ and $\mathcal{M}$
    \STATE Allocate budget and search for direct plan $A_t^{\mathrm{dir}}$; if $\mathcal{K}$ is valid, recheck and update reference plan $A_t^{\mathrm{ref}}$
    \STATE $\mathcal{F}\gets\varnothing$
    \IF{$R_t>1$, $n_P<N_P$, and sufficient budget remains}
        \STATE Form fixed action set $\mathcal{Q}_t$; optimize preparation candidates via CEM and screen by Eq.~\eqref{eq:dcc_preparation_gate}
        \FOR{each shortlisted preparation $P$}
            \STATE Optimize conditional suffix $X$; verify effect gain, net task benefit, and stage/commitment constraints
            \STATE If all checks pass, $\mathcal{F}\gets\mathcal{F}\cup\{(P,X)\}$
        \ENDFOR
    \ENDIF
    \IF{$\mathcal{F}\neq\varnothing$}
        \STATE Select best pair $(P^*,X^*)\in\mathcal{F}$; set $a_t$ to the first step of $P^*$, $n_P\gets n_P+1$, and update $\mathcal{M}, \mathcal{K}$
    \ELSE
        \STATE Set $a_t$ to the first step of $A_t^{\mathrm{ref}}$; update history and remaining suffix in $\mathcal{K}$, and close $\mathcal{M}$
    \ENDIF
    \STATE Execute $a_t$ to observe $o_{t+1}$; append $a_t$ to $\mathcal{A}$ and update cumulative budget usage
\ENDFOR
\STATE \textbf{return} $\mathcal{A}$
\end{algorithmic}
\end{algorithm}

\section{Experiments and Results}
\label{sec:experiments}
\subsection{PushT experiments}

We evaluate DCC-WM on image-goal PushT tasks along three dimensions: whether jointly planning preparation and execution improves success within a fixed horizon, how much explicit preparation contributes when the world model and replanning frequency are held constant, and how Whole-Stage Acceptance shapes both execution quality and physical constraint satisfaction. 
All reported metrics are computed directly from archived evaluation logs without additional runs or task filtering.

\subsubsection{Experimental setup}
\label{sec:setup}
In PushT, a planar pusher manipulates a T-shaped block to match a pose specified by a goal image. 
We construct task instances from sliding windows over the official PushT demonstrations, generating each goal by replaying 30 actions. 
Using seed 20261124, we partition the instances into 64 development tasks, 32 H1 tasks, and 33 H2 tasks with disjoint demonstration sources and initial conditions across splits. 
Because H1 and H2 were accessible during development and derive from demonstrations included in the training corpora of public baselines, we treat them as source-disjoint evaluation sets rather than blind benchmarks.

Observations consist of $224\times224$ RGB images, pusher proprioception, and goal images, with all world-model weights kept frozen. 
Preparation and execution share a horizon of 30 primitive control steps (6 macro-steps $\times$ 5 steps). 
Each task is evaluated over 3 planning seeds ($\{0,1,2\}$), yielding 96 runs on H1 and 99 runs on H2. 
Public baselines run open-loop, whereas DCC-WM and preparation-free MPC replan every 5 steps. 
Planning receives no ground-truth states, rewards, or reference actions; ground-truth states are accessed solely for post-hoc diagnostics.

DCC-WM pairs a frozen DINO-WM and decoder with geometric state readouts extracted from object contours (note that velocities obtained by finite differencing across macro-steps approximate, rather than match, instantaneous ground-truth velocities). 
Full trajectory planning uses 48 candidates, 8 elites, and up to 12 CEM iterations, while preparation search uses 16 candidates, up to 2 iterations, a shortlist of 3 candidates, and at most 2 preparatory macro-steps. 
Predicted transitions are capped at 54,100 per episode. 
At the end of preparation, pusher speed may not exceed 45~px/s, and relative to the zero-control reference, center-of-mass displacement, mean velocity difference, and angular velocity difference are bounded by 6~px, 15~px/s, and 1~rad/s, respectively. 
These constraints apply strictly during the preparation stage.

For external baselines, we evaluate publicly released checkpoints of DINO-WM, JEPA-WM, DDP-WM, and LeWM combined with CEM, MPPI, and iCEM planners, alongside PRISM-MPPI and LeWM+GRASP~\cite{dinowm,jepawm,ddpwm,lewm,prism,grasp}, where LeWM+CEM, LeWM+MPPI, and LeWM+iCEM share the same pretrained weights. 
Standard sampling-based planners run 300 candidates for 30 iterations (9,000 trajectories; 54,000 transitions). 
GRASP retains its native budget of 33,390 transitions alongside gradient-based updates, yielding a distinct compute profile from CEM. 
Since the PRISM prior spans only 25 steps, we zero-pad its final 5 steps while keeping Gaussian proposals active. 
Our primary metric is the joint success rate at step 30.

\begin{table*}[t]
\centering
\caption{Final joint success rates (\%).
H1 and H2 contain 32 and 33 source tasks, respectively, each evaluated with 3 planning seeds.
All methods execute 30 primitive control steps.
DCC-WM uses closed-loop feedback every 5 steps, and the baselines use open-loop execution.
Bold indicates the highest observed mean in each column.}
\label{tab:main}
\small
\setlength{\tabcolsep}{8pt}
\begin{adjustbox}{max width=\linewidth}
\begin{tabular}{lcc}
\toprule
Method & H1 $\uparrow$ & H2 $\uparrow$ \\
\midrule
DINO-WM + CEM~\cite{dinowm}        & $72.92 \pm 4.77$ & $73.74 \pm 6.31$ \\
JEPA-WM + CEM~\cite{jepawm}        & $60.42 \pm 1.80$ & $69.70 \pm 3.03$ \\
DDP-WM + CEM~\cite{ddpwm}          & $72.92 \pm 4.77$ & $75.76 \pm 3.03$ \\
LeWM + CEM~\cite{lewm}             & $56.25 \pm 3.12$ & $50.51 \pm 4.63$ \\
LeWM + MPPI                        & $26.04 \pm 6.51$ & $22.22 \pm 9.74$ \\
LeWM + iCEM                        & $9.38 \pm 3.12$  & $13.13 \pm 3.50$ \\
PRISM-MPPI~\cite{prism}            & $39.58 \pm 1.80$ & $52.53 \pm 4.63$ \\
LeWM + GRASP (CEM sync)~\cite{grasp} & $30.21 \pm 4.77$ & $35.35 \pm 1.75$ \\
DCC-WM & $\mathbf{83.33 \pm 1.80}$ & $\mathbf{78.79 \pm 3.03}$ \\
\bottomrule
\end{tabular}
\end{adjustbox}
\end{table*}

\subsubsection{Comparative results}
DCC-WM achieves joint success rates of $(83.33\pm1.80)\%$ on H1 and $(78.79\pm3.03)\%$ on H2 (158/195 overall), outperforming the strongest open-loop baselines in Table~\ref{tab:main} by 10.41 and 3.03 percentage points, respectively. 
Since the open-loop baselines operate without intermediate feedback, these margins reflect the combined contribution of closed-loop replanning and explicit preparation. 
Even with identical LeWM weights, planner choice and priors matter considerably under short horizons: CEM ($56.25\%/50.51\%$) outperforms both MPPI and iCEM, while incorporating the PRISM prior lifts MPPI to $39.58\%/52.53\%$. 
Consequently, cross-model gaps—including the GRASP numbers under this 30-step configuration—should not be read as standalone rankings of the underlying world models.

\begin{figure*}[t]
\centering
\IfFileExists{figures/pusht_trajectory_mechanism.png}{%
  \includegraphics[width=.7\textwidth]{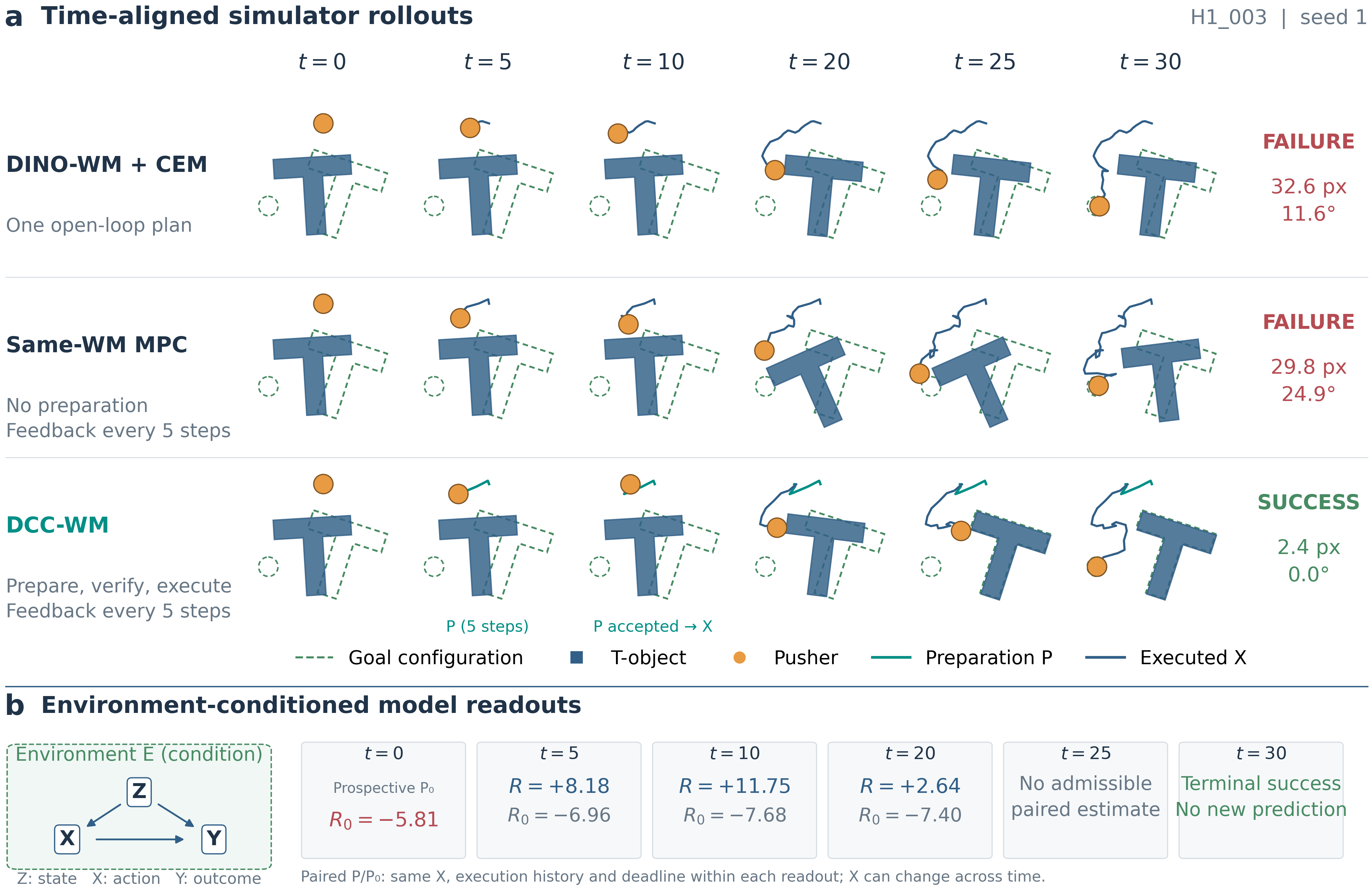}%
}{}
\caption{\textbf{Time-aligned analysis of preparation, acceptance, and execution.} For \texttt{H1\_003}, actual trajectories are compared from the same start, goal, and 30-step budget.
\textbf{a} The dashed green outline indicates the goal, blue the T-shaped object, orange the pusher, and cyan the preparatory trajectory. 
Over the first two macro-steps, DCC-WM repositions the contact configuration while leaving the object's center of mass nearly stationary, accepting the full preparation segment at $t=10$ (primitive steps). 
The resulting final translation and angular errors are $32.6\,\mathrm{px}/11.6^\circ$ for DINO-WM+CEM, $29.8\,\mathrm{px}/24.9^\circ$ for preparation-free MPC, and $2.4\,\mathrm{px}/0.0^\circ$ for DCC-WM, evaluated by the joint success metric.
\textbf{b} Context $E$ indexes the core graph retaining $Z\to X$, $Z\to Y$, and $X\to Y$. 
$R/R_0$ denote archived model predictions computed with fixed $X$, execution history, and deadline within each group (allowing $X$ to update across timestamps). 
The $t=0$ entry corresponds to the equal-duration reference $P_0$ for the initial candidate round rather than a measured initial response; at $t=25$, the post-preparation environment is retained without a valid paired readout, and no prediction is issued at the terminal step.}
\label{fig:mechanism}
\end{figure*}

\subsubsection{Ablation and controller analysis}
\label{sec:ablation}
\paragraph{Contribution of explicit preparation.}
Table~\ref{tab:ablation} summarizes the ablation results
and compares different controller variants.
To isolate the effect of preparation, we evaluate a preparation-free control that shares the same frozen world model, 5-step replanning interval, and total budget, disabling only explicit preparation and segment acceptance. 
Enabling DCC-WM yields 4 additional successes on H1 and 3 on H2 ($+4.17$ and $+3.03$ percentage points), while lowering $\mathcal{L}_J$ from $3.328$ and $3.345$ to $2.437$ and $2.656$ (reductions of $26.8\%$ and $20.6\%$). 
Although the cost reductions are substantial, the corresponding Holm-adjusted $p$-values for success rate in Table~\ref{tab:paired} are both $0.50$.

\begin{table*}[t]
\centering\small
\caption{Ablation of the preparation mechanism and comparison of controller variants.
Success rates across 3 planning seeds are reported as the mean $\pm$ standard deviation (\%).
$\mathcal{L}_J$ and $\mathcal{L}_T$ are mean dimensionless errors over all runs.
Lower values are better.
Each variant uses a different control policy, so differences between rows reflect changes in policy design.}
\label{tab:ablation}
\setlength{\tabcolsep}{5pt}
\begin{adjustbox}{max width=\linewidth}
\begin{tabular}{lccc ccc}
\toprule
 & \multicolumn{3}{c}{H1} & \multicolumn{3}{c}{H2}\\
\cmidrule(lr){2-4}\cmidrule(lr){5-7}
Controller & Success $\uparrow$ & $\mathcal{L}_J\downarrow$ & $\mathcal{L}_T\downarrow$ & Success $\uparrow$ & $\mathcal{L}_J\downarrow$ & $\mathcal{L}_T\downarrow$\\
\midrule
DCC-WM MPC (no preparation) & $79.17 \pm 1.80$ & 3.328 & 2.349 & $75.76 \pm 3.03$ & 3.345 & 2.391 \\
Stepwise preparation control & $82.29 \pm 1.80$ & 2.726 & 1.816 & $77.78 \pm 1.75$ & 3.087 & 2.398 \\
Local continuation control & $84.38 \pm 3.12$ & 2.295 & 1.369 & $78.79 \pm 3.03$ & 2.851 & 2.172 \\
DCC-WM (full stage gate) & $83.33 \pm 1.80$ & 2.437 & 1.439 & $78.79 \pm 3.03$ & 2.656 & 1.985 \\
\bottomrule
\end{tabular}
\end{adjustbox}
\end{table*}

\begin{table}[t]
\centering\footnotesize
\caption{Differences in success rate (percentage points) between DCC-WM and MPC without preparation, paired by source.
Estimates use 10,000 bootstrap resamples of sources (seed 20261204).
$p_{\mathrm{H}}$ denotes the Holm-adjusted two-sided $p$ value.}
\label{tab:paired}\setlength{\tabcolsep}{3pt}
\begin{adjustbox}{max width=\linewidth}
\begin{tabular}{lcccc}
\toprule
Split & $\Delta$ (pp) & 95\% CI (pp) & $p$ & $p_{\mathrm{H}}$\\
\midrule
H1 & $+4.17$ & $[+0.00,\,+9.38]$ & $0.250$ & $0.500$ \\
H2 & $+3.03$ & $[-1.01,\,+9.09]$ & $0.500$ & $0.500$ \\
\bottomrule
\end{tabular}
\end{adjustbox}
\end{table}

\paragraph{Role and trade-offs of Whole-Stage Acceptance.}
While the local continuation controller relies solely on step-wise feedback to extend preparation, DCC-WM retains the stage-start state and evaluates consecutive preparatory steps as a single segment against $P_0$ under a shared center-of-mass displacement budget. 
This segment-level view produces a modest shift in accuracy and success across splits: on H2, DCC-WM matches the local controller's $78/99$ successes while lowering $\mathcal{L}_J$ from $2.851$ to $2.656$; on H1, successes move from $81/96$ to $80/96$ and $\mathcal{L}_J$ rises from $2.295$ to $2.437$. 
Overall, the pooled mean $\mathcal{L}_J$ edges down from $2.577$ to $2.548$ at the cost of one fewer success, highlighting a mild accuracy--success trade-off. 
More importantly, an offline audit confirms that actual $Z$-constraint violations during multi-step preparation stages drop from $6/33$ with local continuation to $0/17$ with DCC-WM, though $9/167$ violations remain across all preparation stages combined (Table~\ref{tab:stage}).

\subsubsection{Qualitative analysis of the mechanism}
\paragraph{Contact conditions and action effects.}
Fig.~\ref{fig:mechanism} aligns the executed trajectories with internal model predictions. 
We define the context $E=(r,\theta)$ using the pusher's relative position $r$ in the object's local frame, and collect the object's center of mass, pusher and object velocities, and object angular velocity into the constraint state $Z$. 
Given a preparation prefix $P$, execution history $H$, and suffix $X$, the response and paired gain are
\begin{align}
 \widehat R(P,H,X)&=\widehat{\mathcal{L}}_T(P,H,0)-\widehat{\mathcal{L}}_T(P,H,X),\\
 \widehat G(P,H,X)&=\widehat R(P,H,X)-\widehat R(P_0,H,X),
 \label{eq:effect}
\end{align}
where $P_0$ is an equal-duration zero-control reference and all branches share the same deadline. 
Requiring both $\widehat R > 0$ and $\widehat G > 0$ ensures that the action actively lowers goal error while delivering greater benefit after preparation than under the reference, ruling out prefixes chosen merely because they fail less badly. 
In \texttt{H1\_003} (seed 1), the predicted response at $t=10$ shifts from $-7.68$ under the reference to $+11.75$ after preparation, illustrating how preparatory moves unlock downstream efficacy. 
Note that because $X$ may be updated at later timestamps, shifts across time steps cannot be attributed solely to $E$; furthermore, online $P_0$ values are model predictions paired with archived trajectory replays. 
\ref{sec:supplement} examines a failure case where JEPA-WM succeeds while DCC-WM fails.

\subsection{Offline action planning experiments on a physical phantom}

We evaluate offline planning on the MPD Grasp--Lift--Touch (GLT) dataset recorded on a physical phantom~\cite{Scheikl2024MPD}, which contains 50 demonstration trajectories spanning 4,866 frames sampled at 10\,Hz. 
Splitting strictly by full trajectory (seed 42), we assign 35 trajectories to training and 15 to testing, computing all normalization statistics and action-retrieval priors exclusively from the training split. 
Each action specifies two-dimensional position targets for the left and right tools plus a one-dimensional gripper target. 
Anchored at frame 5, methods plan action sequences over horizons of $1.2$, $4$, and $6\,\mathrm{s}$ toward goals given by the recorded future frame and its five-dimensional tool state. 
All baselines share identical history and goal inputs; DCC-WM additionally incorporates force and torque measurements up to the anchor frame to form a load proxy, while no method sees intermediate future observations, future forces/torques, or reference actions. 
We report the normalized mean absolute error (NMAE), obtained by normalizing each dimension's absolute error by its training-set standard deviation before averaging, computed per seed over the 15 test trajectories and summarized as the mean and sample standard deviation across three random seeds.
\begin{table*}[t]
\centering
\caption{Offline action planning results for GLT on a physical phantom.
Values are the mean $\pm$ standard deviation of NMAE. Lower values are better.
Bold indicates the best result, and underlining indicates the best external baseline.}
\label{tab:real_glt_results}
\small
\setlength{\tabcolsep}{6pt}
\begin{adjustbox}{max width=\linewidth}
\begin{tabular}{lccc}
\toprule
Method & 1.2\,s & 4\,s & 6\,s \\
\midrule
DINO-WM + CEM
& $0.0764\pm0.0009$
& $0.3027\pm0.0017$
& $0.5441\pm0.0024$ \\
JEPA-WM + CEM
& $0.0693\pm0.0027$
& $\underline{0.2931\pm0.0029}$
& $0.5267\pm0.0008$ \\
LeWM + CEM
& $0.0807\pm0.0003$
& $0.3042\pm0.0019$
& $0.5463\pm0.0031$ \\
LeWM + MPPI
& $0.2169\pm0.0018$
& $0.3540\pm0.0073$
& $0.5842\pm0.0094$ \\
LeWM + iCEM
& $0.5599\pm0.0230$
& $0.5265\pm0.0442$
& $0.6871\pm0.0200$ \\
DDP-WM + CEM
& $\underline{0.0440\pm0.0013}$
& $0.3030\pm0.0001$
& $0.5457\pm0.0000$ \\
PRISM-MPPI
& $0.3422\pm0.0157$
& $0.3623\pm0.0186$
& $\underline{0.4035\pm0.0071}$ \\
LeWM + GRASP
& $0.1689\pm0.0125$
& $0.3636\pm0.0011$
& $0.5744\pm0.0049$ \\
DCC-WM
& $\mathbf{0.0213\pm0.0005}$
& $\mathbf{0.0839\pm0.0008}$
& $\mathbf{0.1282\pm0.0004}$ \\
\bottomrule
\end{tabular}
\end{adjustbox}

\end{table*}
As shown in Table~\ref{tab:real_glt_results}, DCC-WM achieves the lowest NMAE at all three planning horizons, reducing mean error by $51.6\%$ relative to DDP-WM + CEM at $1.2\,\mathrm{s}$, $71.4\%$ relative to JEPA-WM + CEM at $4\,\mathrm{s}$, and $68.2\%$ relative to PRISM-MPPI at $6\,\mathrm{s}$ (each compared against the strongest external baseline at that horizon). 
Although errors naturally grow with the horizon, DCC-WM preserves a substantial margin at medium and long horizons with low variance across seeds, underscoring its ability to reproduce recorded actions offline on this physical phantom—while leaving finer-grained module attribution to dedicated ablations.

\begin{figure*}[t]
\centering
\IfFileExists{figures/real_glt_case_strong_baselines.png}{%
  \includegraphics[width=0.6\textwidth]{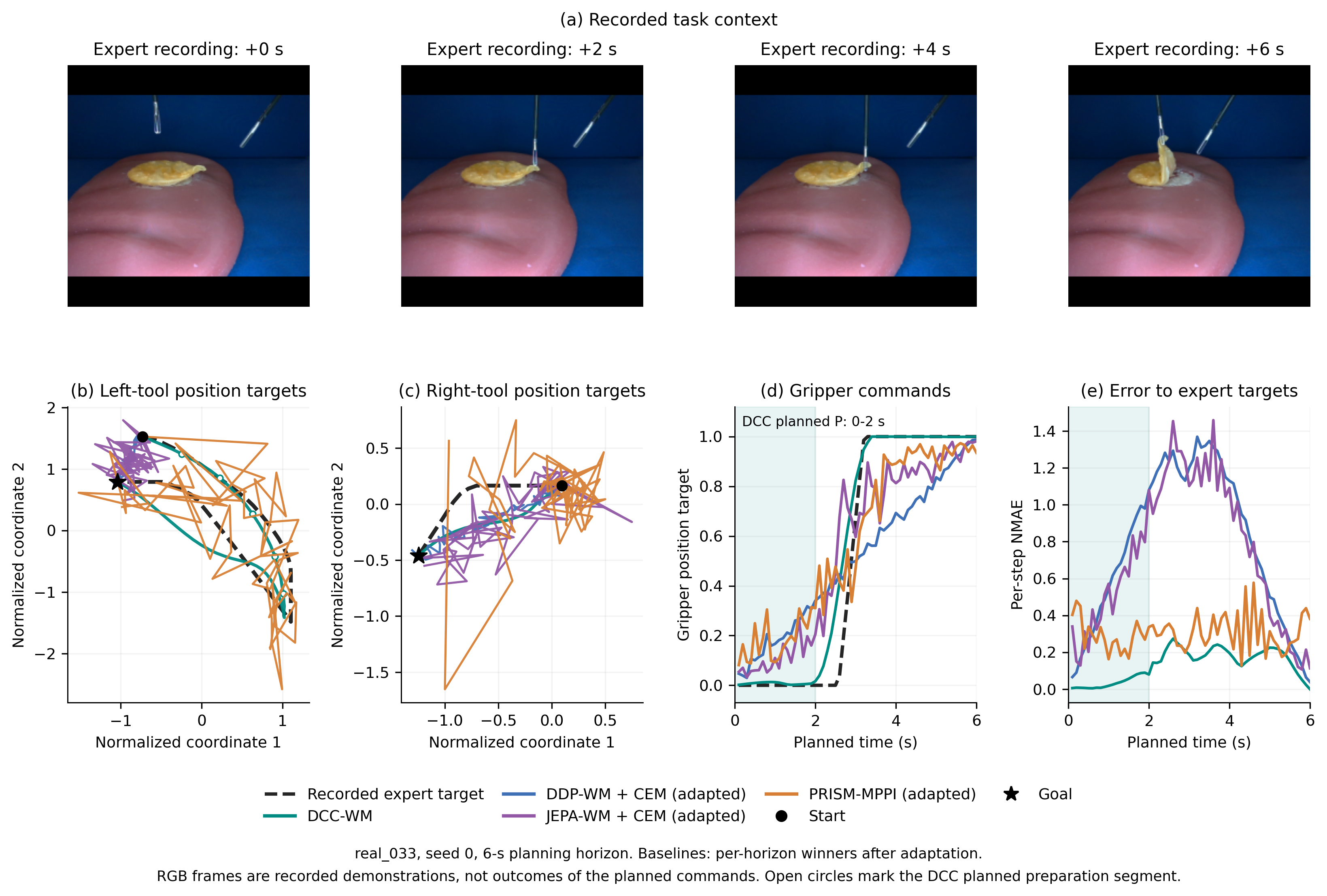}%
}{}
\caption{Offline comparison between recorded GLT trajectories and planned actions. 
Shown is the upper-median case (ranked by DCC-WM error) among seed-0 runs that accepted preparation at the $6\,\mathrm{s}$ horizon. 
(a) Expert recording frames. 
(b,c) Left and right tool position targets standardized with training-set statistics. 
(d) Gripper commands. 
(e) Per-step NMAE. 
Dashed black lines denote recorded actions; green, blue, and orange correspond to DCC-WM, adapted DINO-WM, and adapted PRISM, respectively. 
Open circles and the light green band highlight the $2\,\mathrm{s}$ preparation segment selected by DCC-WM.}
\label{fig:real_glt_case}
\end{figure*}

\paragraph{Visual analysis of action sequences.}
Beyond the aggregate reductions in Table~\ref{tab:real_glt_results}, Fig.~\ref{fig:real_glt_case} exposes how tool-position targets, gripper commands, and per-step errors unfold over time. 
For this case, DCC-WM reaches an NMAE of $0.1291$, compared with $0.7712$ for adapted DINO-WM and $0.3041$ for adapted PRISM. 
Tracking the full sequence makes clear that methods diverge sharply at intermediate steps, confirming that terminal goal alignment alone cannot capture overall plan quality.

\begin{figure}[htbp]
\centering
\IfFileExists{figures/real_glt_mechanism.png}{%
  \includegraphics[width=\linewidth]{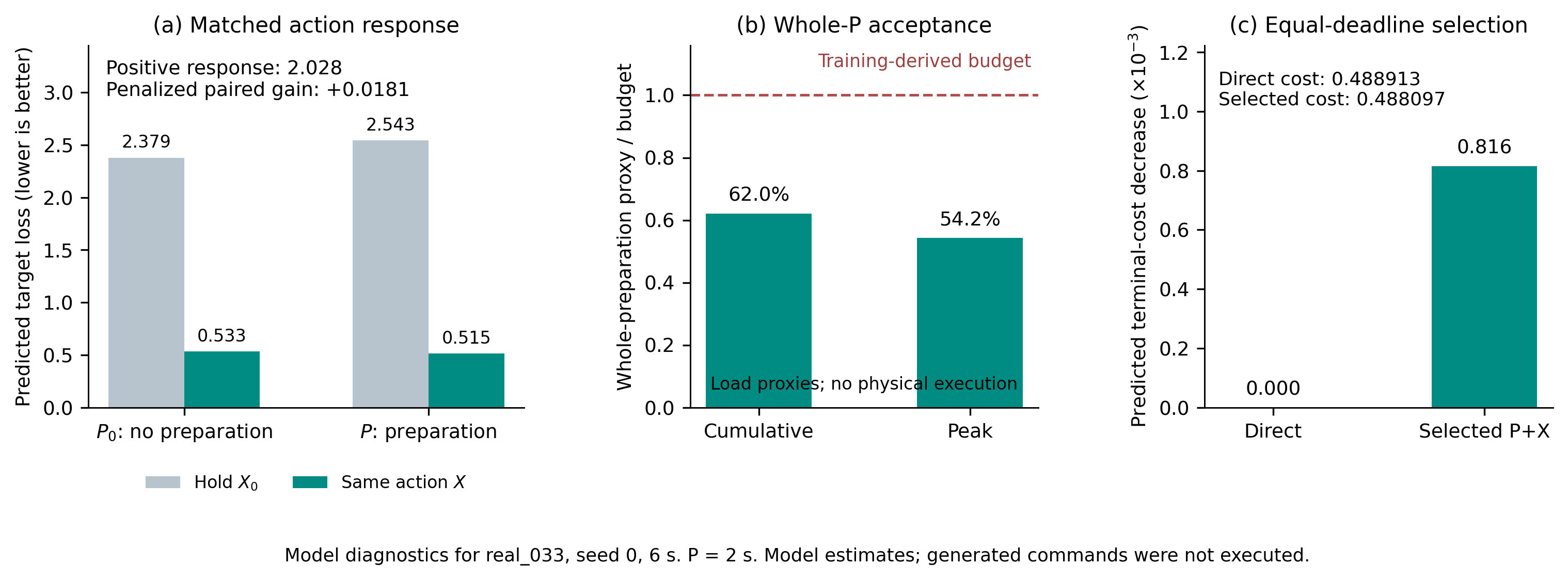}%
}{}
\caption{Preparation acceptance analysis derived from archived model outputs. 
(a) Predicted goal losses for the same subsequent action $X$ and hold action $X_0$ under preparation $P$ versus an equal-duration hold $P_0$. 
(b) Cumulative and peak load proxies across the preparation segment relative to their respective budgets. 
(c) Reduction in predicted terminal cost over direct planning when both candidates are re-evaluated within the same batch. 
All reported responses, loads, and terminal costs represent model estimates rather than direct evidence of reduced tissue damage or clinical safety.}
\label{fig:real_glt_mechanism}
\end{figure}

\paragraph{Visualization of the preparation decision.}
Fig.~\ref{fig:real_glt_mechanism} traces how the controller arrives at its acceptance decision in the same example. 
Holding the entire subsequent action sequence $X$ fixed, preparation yields a positive response of $2.0281$ and a penalized paired gain of $0.0181$, while cumulative and peak load proxies remain within $62.0\%$ and $54.2\%$ of their respective budgets. 
Re-evaluating all candidates over the full horizon lowers the predicted terminal cost of the chosen plan from $0.488913$ to $0.488097$. 
Mechanistically, the controller first reshapes the external operating context $E$ (which indexes the causal graph rather than appearing as a node inside it) and then evaluates the $X\!\rightarrow\!Y$ response subject to the constraints on $Z$. 
Across the 45 test instances (15 trajectories $\times$ 3 seeds), preparation is selected in $0/45$, $9/45$, and $14/45$ cases at $1.2\,\mathrm{s}$, $4\,\mathrm{s}$, and $6\,\mathrm{s}$, demonstrating that DCC-WM engages preparation selectively and reverts to direct planning when it is unnecessary.

At the $6\,\mathrm{s}$ horizon, direct planning with the same action prior achieves an NMAE of $0.1297\pm0.0007$, the action prior alone reaches $0.1274\pm0.0000$, and full DCC-WM attains $0.1282\pm0.0004$.

\subsection{Action planning with world models for closed-loop ultrasound navigation}
\label{sec:sonogym}

We next evaluate whether DCC-WM can leverage ultrasound images and learned action-conditioned dynamics to guide a robotic probe to a target imaging plane under a limited interaction budget. 
Because the world model predicts candidate outcomes while an independent simulator determines physical goal attainment, we track predicted cost reductions and actual task completion separately.

\paragraph{Task setting, public data, and preprocessing.}
\label{sec:sonogym-data}
We adopt the single-patient, model-based ultrasound navigation task in SonoGym~\cite{ao2025sonogym} using the \texttt{Isaac-robot-}\allowbreak\texttt{US-guidance-}\allowbreak\texttt{v0-single} subset of the public dataset~\cite{sonogymdata}. 
The environment pairs a KUKA robotic arm and an ultrasound probe with an anatomical model reconstructed from the CT scan of patient s0010, where simulated ultrasound images are rendered over CT geometry and the target plane bisects the L4 vertebral body. 
The subset comprises 2,048 trajectories (612,352 raw frames), organized into 32 batches of 64 trajectories each as inferred from the authors' collection script. 
With random seed 42, we partition these batches into 22 training (1,408 trajectories), 5 validation (320), and 5 offline test batches (320); because this split operates at the batch level, it does not enforce patient-level separation. 
RGB images are aspect-ratio padded and resized to $98\times98$, and subsampling every 6 frames yields 102,400 frames and 100,352 within-trajectory transitions. 
All normalization parameters and action-support bounds are estimated exclusively from the training set after verifying action alignment.

Each primitive control $a_t\in\mathbb{R}^{3}$ comprises two translational components and one angular component. 
Because observations are logged post-execution, we define the macro-action bridging frames $o_i$ and $o_{i+6}$ as
\begin{equation}
u_i=\operatorname{concat}(a_{i+1},\ldots,a_{i+6})\in\mathbb{R}^{18},
\label{eq:sonogym-macro}
\end{equation}
preserving the full 6-step control sequence and its angular components. 
Note that both proprioceptive state fields in the dataset are zero-filled placeholders carrying no actual probe pose.

At each replanning step, the planner receives the 3 most recent ultrasound frames, the target image, and the two preceding macro-actions, with no access to ground-truth patient/probe poses or target residuals. 
Every method plans 8 macro-actions ahead and executes the first two before re-observing, within an episode cap of 50 macro-actions (300 primitive steps) and 60,000 predicted macro-transitions. 
Although model runtimes and compute profiles differ, all methods operate under identical environment-interaction and prediction-step budgets. 
Because recording metadata and simulation steps are not perfectly synchronized, planning horizons and plot axes are reported in primitive control steps. 
Evaluations run in the official SonoGym environment under Isaac Sim 5.0 and Isaac Lab 2.2: to ensure the target yaw of $3.14$~rad is reachable, we raise the yaw command upper bound from $3.0$~rad to $3.5$~rad across all methods while preserving training-set per-step action bounds, and restore the patient's rigid-body state to its initial configuration before each reset to guarantee matched starts.

An independent evaluator reads actual robot states post-execution and projects them onto the task axes. 
Let $p_t, p^\star$ denote probe and target positions along the two translational axes, and $\theta_t, \theta^\star$ their yaw angles; the tracking errors are
\begingroup
\small
\begin{align}
    e_p(t) &= \lVert p_t-p^\star\rVert_2,\\
    e_\theta(t) &= \left|\operatorname{atan2}\!\left(
        \sin(\theta_t-\theta^\star),\cos(\theta_t-\theta^\star)
    \right)\right|.
\end{align}
\endgroup
Task success requires $e_p\leq5$~mm and $e_\theta\leq5^\circ$ across two consecutive macro-observations, while terminal translation and yaw errors are averaged over all episodes including failures. 
Ground-truth physical poses are reserved strictly for evaluation and never enter planner inputs or task-adaptation heads.

All compared methods pair a world model with a planner, locally adapted to SonoGym under a standardized interface covering images, actions, splits, physical targets, action bounds, and episode budgets. 
Goal-conditioned action proposals and visual cost heads are trained using differences between expert controls and their terminal values.
\begin{table*}[t]
\centering
\caption{Closed-loop ultrasound navigation on SonoGym.
Results are reported as mean $\pm$ sample standard deviation
across three seeds, with 32 episodes per seed.
Terminal errors include failed episodes.}
\label{tab:sonogym_results}
\setlength{\tabcolsep}{10pt}
\renewcommand{\arraystretch}{1.15}
\begin{adjustbox}{max width=\linewidth}
\begin{tabular}{lccc}
\toprule
Method
& Success rate (\%) $\uparrow$
& Translation error (mm) $\downarrow$
& Yaw error ($^\circ$) $\downarrow$ \\
\midrule
DINO-CEM
& $66.67 \pm 6.51$ & $4.14 \pm 0.98$ & $8.98 \pm 1.07$ \\
JEPA-CEM
& $69.79 \pm 4.77$ & $3.47 \pm 0.81$ & $7.63 \pm 1.19$ \\
LeWM-CEM
& $67.71 \pm 7.22$ & $3.17 \pm 0.54$ & $7.82 \pm 0.45$ \\
LeWM-MPPI
& $64.58 \pm 4.77$ & $3.12 \pm 0.44$ & $8.33 \pm 0.89$ \\
LeWM-iCEM
& $70.83 \pm 1.80$ & $3.71 \pm 0.53$ & $7.40 \pm 1.50$ \\
DDP-CEM
& $71.88 \pm 3.13$ & $2.96 \pm 0.28$ & $7.62 \pm 0.47$ \\
PRISM-MPPI
& $63.54 \pm 4.77$ & $3.53 \pm 0.12$ & $9.20 \pm 1.02$ \\
LeWM-GRASP
& $68.75 \pm 8.27$ & $3.27 \pm 0.42$ & $7.59 \pm 0.60$ \\
\textbf{DCC-WM}
& $\mathbf{73.96 \pm 1.80}$
& $\mathbf{2.75 \pm 0.17}$
& $\mathbf{6.96 \pm 0.18}$ \\
\bottomrule
\end{tabular}
\end{adjustbox}
\end{table*}
As shown in Table~\ref{tab:sonogym_results}, DCC-WM achieved the highest mean success rate of all methods evaluated, at $(73.96 \pm 1.80)\%$.
It also achieved the lowest mean translation and yaw errors, at $2.75 \pm 0.17$~mm and $(6.96 \pm 0.18)^\circ$, respectively.
Compared with DDP-CEM, the baseline with the highest mean success rate, DCC-WM increased the success rate by $2.08$ percentage points and reduced translation and yaw errors by $0.21$~mm and $0.66^\circ$, respectively.
Because terminal errors include both successful and failed episodes, these reductions reflect performance across the entire evaluation set.
The standard deviation of the success rate was also lower for DCC-WM than for DDP-CEM ($1.80$ vs.\ $3.13$ percentage points), indicating less variation across the three random seeds evaluated.

\begin{table*}[t]
\centering
\caption{Motion efficiency in successful SonoGym navigation episodes.
For each motion metric, we first average over successful episodes for each random seed and then report the mean and sample standard deviation of the three seed means (mean $\pm$ standard deviation).
We sample the physical pose after every six primitive control commands to compute path length and cumulative yaw rotation.
The statistics cover all actions during preparation and execution.
Bold indicates the best value in each column.}
\label{tab:sonogym_motion_efficiency}
\setlength{\tabcolsep}{8pt}
\renewcommand{\arraystretch}{1.15}
\begin{adjustbox}{max width=\linewidth}
\begin{tabular}{lcccc}
\toprule
Method
& \shortstack{Successful/total\\episodes $\uparrow$}
& \shortstack{Control steps\\to completion $\downarrow$}
& \shortstack{Sampled path\\length (mm) $\downarrow$}
& \shortstack{Cumulative yaw\\rotation ($^\circ$) $\downarrow$} \\
\midrule
DINO-CEM
& $64/96$
& $\mathbf{130.50 \pm 0.12}$
& $\mathbf{78.92 \pm 1.39}$
& $54.91 \pm 1.56$ \\
JEPA-CEM
& $67/96$
& $158.29 \pm 6.44$
& $81.72 \pm 0.93$
& $53.15 \pm 1.17$ \\
LeWM-CEM
& $65/96$
& $159.79 \pm 3.97$
& $84.13 \pm 1.45$
& $52.39 \pm 2.11$ \\
LeWM-MPPI
& $62/96$
& $155.93 \pm 7.42$
& $83.19 \pm 3.24$
& $54.74 \pm 0.33$ \\
LeWM-iCEM
& $68/96$
& $158.03 \pm 0.53$
& $83.39 \pm 2.42$
& $53.18 \pm 1.58$ \\
DDP-CEM
& $69/96$
& $153.29 \pm 3.26$
& $81.08 \pm 0.66$
& $53.18 \pm 1.88$ \\
PRISM-MPPI
& $61/96$
& $134.92 \pm 5.33$
& $79.75 \pm 1.31$
& $57.90 \pm 2.19$ \\
LeWM-GRASP
& $66/96$
& $149.16 \pm 3.98$
& $82.03 \pm 1.24$
& $\mathbf{51.34 \pm 1.29}$ \\
DCC-WM
& $\mathbf{71/96}$
& $157.23 \pm 11.32$
& $81.84 \pm 1.63$
& $52.05 \pm 0.63$ \\
\bottomrule
\end{tabular}
\end{adjustbox}
\end{table*}

Table~\ref{tab:sonogym_motion_efficiency} highlights the trade-off between task completion and execution cost. 
Across each method's successful episodes, DINO-CEM uses the fewest control steps on average and traverses the shortest mean translational path computed from sampled poses, whereas LeWM-GRASP incurs the smallest mean cumulative yaw rotation. 
DCC-WM completes the highest number of episodes overall (71 of 96), and in its successful runs averages $3.94$ more control steps and a $0.76$~mm longer sampled path than DDP-CEM while reducing cumulative yaw rotation by $1.13^\circ$—the second-lowest across all evaluated methods.

\section{Conclusion}
\label{sec:conclusion}

We introduced DCC-WM, a world-model planning framework grounded in Demasking Causal Construction (DCC) that actively shapes interaction conditions through preparatory actions to unlock the efficacy of subsequent target actions. 
By integrating Paired Effect Assessment, constrained preparation search, and closed-loop Feedback Validation, DCC-WM separates the direct utility of preparation from its downstream leverage and determines at runtime when to prepare and when to commit to execution.

Empirically, DCC-WM achieves consistent gains across simulated, real-phantom, and closed-loop robotic domains. 
On PushT, it reaches success rates of $83.33\%$ on H1 and $78.79\%$ on H2, surpassing the strongest external baselines by $10.41$ and $3.03$ percentage points, respectively. 
On the real-phantom GLT dataset, it reduces NMAE by $51.6\%$, $71.4\%$, and $68.2\%$ at horizons of $1.2\,\mathrm{s}$, $4\,\mathrm{s}$, and $6\,\mathrm{s}$. 
In closed-loop ultrasound navigation on SonoGym, it attains the highest success rate ($73.96\%$) alongside the lowest mean terminal translation and yaw errors ($2.75$~mm and $6.96^\circ$).

Taken together, these findings underscore the value of treating execution conditions as variables to be constructed rather than fixed constraints. 
Because current performance remains tied to world-model prediction fidelity and state readout accuracy, promising directions for future work include more robust causal effect estimation and broader validation across diverse physical environments and patient anatomies.

\section*{Acknowledgments}

\appendix
\section{Task settings, hyperparameters, and offline adaptation}
\label{app:task_definitions}

\subsection{Online PushT task definition and state readout}

In PushT, we define the context and constraint state, respectively, as
\begin{equation}
    \begin{aligned}
        E &= (r, \theta_T),\\
        r &= \mathbf{R}(-\theta_T)(p_R - p_T),\\
        Z &= (c_T, v_R, \bar v_C, \omega_T),
    \end{aligned}
    \label{eq:dcc_pusht_ez}
\end{equation}
where $p_R$ is the pusher position, $p_T$ is the rigid-body reference point of the object, $c_T$ is its center of mass, and $\bar v_C$ is the mean velocity of the center of mass between macro-steps.
The relative position $r$ and orientation $\theta_T$ describe the interaction configuration before execution.
We use $Z$ to constrain the displacement and changes in motion induced by preparation.

During online inference, we freeze the existing world model and its image decoder.
We extract the current object pose from contour geometry in the observed image and the predicted pose from the decoded predicted image.
We recover proprioceptive information from the model output.

The object goal error is
\begin{equation}
    \widehat L_{T,t}(A)
    =
    \left\|
        \frac{\hat p_T - p_T^g}{20}
    \right\|_2^2
    +
    \left(
        \frac{\operatorname{wrap}(\hat\theta_T - \theta_T^g)}{\pi/9}
    \right)^2,
    \label{eq:dcc_object_cost}
\end{equation}
Including the pusher goal error gives the full task error
\begin{equation}
    \widehat J_t(A)
    =
    \widehat L_{T,t}(A)
    +
    \left\|
        \frac{\hat p_R - p_R^g}{20}
    \right\|_2^2.
    \label{eq:dcc_joint_cost}
\end{equation}

The context change check $\mathcal{C}_E(P, P_0)$ is
\begin{equation}
    \|\hat r_P - \hat r_0\|_2 > \epsilon_r
    \ \lor\
    |\operatorname{wrap}(\hat\theta_P - \hat\theta_0)| > \epsilon_\theta.
\end{equation}
The constraint state check $\mathcal{C}_Z(P, P_0)$ limits the displacement of the center of mass relative to the reference branch, the pusher speed at the end of preparation, the difference in mean velocity of the center of mass, and the difference in angular velocity.
The respective bounds are given by
\begin{equation}
    \begin{bmatrix}
        \|\hat c_P - \hat c_0\|_2\\
        \|\hat v_{R,P}\|_2\\
        \|\hat{\bar v}_{C,P} - \hat{\bar v}_{C,0}\|_2\\
        |\hat\omega_P - \hat\omega_0|
    \end{bmatrix}
    \le
    \begin{bmatrix}
        b_c\\b_R\\b_C\\b_\omega
    \end{bmatrix},
    \label{eq:dcc_z_guard}
\end{equation}
where the prefix state is read from a separate prediction for the prefix. The overall preparation score is
\begin{equation}
    \widehat J_t^{\,P}(P, X)
    =
    \widehat J_t(P \oplus X)
    +
    \lambda_Z
    \left(
        \frac{\|\hat c_P - \hat c_0\|_2}{20}
    \right)^2.
    \label{eq:dcc_prepare_score}
\end{equation}

The state used for Feedback Validation is $\eta(o_t) = (r_t, \theta_t, c_t, v_{R,t}, \bar v_{C,t}, \omega_t)$.
We use wrapped distance for angular errors and Euclidean distance for vector components.
In PushT, the reference preparation $P_0$ and the no-execution baseline $X_0$ correspond to zero relative displacement commands in the original action space, encoded through a common action normalization interface.
The preparation search optimizes one macro-step at a time and sets the last two primitive control steps to zero relative displacement to stabilize the end of the segment.

\subsection{PushT hyperparameters}

The PushT experiments use $H = 6$ macro-steps of $5$ primitive control steps each.
Each task allows at most $N_P = 2$ preparatory macro-steps and $54{,}100$ predicted state transitions for online candidate evaluation.
The fixed action set has size $K = 4$.
The preparation search samples $16$ candidates per round for at most $2$ rounds and shortlists $3$ candidates.
CEM for conditional execution uses $48$ samples, $8$ elites, and up to $12$ update rounds, subject to the remaining query budget.
The default thresholds are $\epsilon_\Gamma = 0.01$ and $\epsilon_\Delta = 10^{-6}$.
The benefit threshold for the full task is $\delta(J) = 0.02 + 0.01\max(J, 0)$.

\subsection{Offline adaptation to GLT}

The GLT action interface specifies position targets for both tools and a gripper target.
During preparation, the left tool position and gripper configuration can change while the right tool target remains fixed.
Execution restores all native control coordinates.
Accordingly, $E$ comprises the predicted left tool position and gripper configuration, and $Z$ is a predicted proxy for the standardized external load.
The mechanism score is the sum of the visual representation error relative to the goal and the right tool target error.

Because the interface uses absolute target commands, $P_0$ holds the initial position targets and $X_0$ holds the tool targets reached at the end of preparation in each branch.
Paired comparisons use identical task execution commands $X$ under $P$ and $P_0$.
Acceptance also requires that the predicted readouts lie within the support of the training data and that the peak and cumulative load proxies over the full preparation segment remain within budget.
The offline implementation generates complete action proposals from a memory of training trajectories and searches for bounded, smooth residuals around them.
It then screens candidates in sequence for gain with fixed actions, a positive response to the selected action, compliance with constraints over the entire preparation segment, and sufficient terminal benefit at the same deadline.

\section{Supplementary diagnostics and reproducibility}
\label{sec:supplement}

\subsection{Physical diagnostics for all stages and consecutive multi-step stages}
\begin{table}[htbp]
\centering\footnotesize
\caption{Audit of physical constraints in the pooled H1 and H2 records. \emph{All} covers every maximal preparation stage. \emph{Multi-macro} covers the subset spanning at least two consecutive macro-steps.
The last column counts stages in which the selected action had both a positive response and a positive gain during offline replay.
The policies triggered different sets of stages, so the counts do not constitute a matched comparison.}
\label{tab:stage}\setlength{\tabcolsep}{3pt}
\begin{adjustbox}{max width=\linewidth}
\begin{tabular}{llrrr}
\toprule
Policy & Stage set & $N$ & $Z$ violations & $R>0,\ G>0$\\
\midrule

Local continuation & All & 161 & 14 & 88\\
Local continuation & Multi-macro & 33 & 6 & 19\\
DCC-WM (full stage gate) & All & 167 & 9 & 91\\
DCC-WM (full stage gate) & Multi-macro & 17 & 0 & 13\\

\bottomrule
\end{tabular}
\end{adjustbox}
\end{table}
The number of preparation stages spanning multiple consecutive macro-steps fell from 33 with the local continuation controller to 17 with DCC-WM.
DCC-WM changed both the way constraints were evaluated and the composition of the selected preparation stages.
Physical constraint violations still occurred across the full set of preparation stages, indicating that acceptance based on decoded predictions and geometric readouts is sensitive to prediction and readout errors.
Zero violations in the archived multi-step stages do not imply a zero violation probability in the population.

\subsection{Early mechanism controls}
Table~\ref{tab:historical} reports early mechanism controls separately from the main experiments.
The relative-gain control screens preparation candidates using only paired gain.
The stepwise preparation control (positive-response control) additionally requires a positive goal response to the selected action.
The frozen-suffix control keeps the suffix fixed after preparation without reoptimization.
The latter two controls come from the same early batch and assess the effect of suffix adaptation within that batch.
They do not constitute independent ablations of the corresponding modules in the full DCC-WM.

\begin{table*}[t]
\centering\small
\caption{Early mechanism controls.
Success rates are reported as the mean $\pm$ standard deviation across 3 seeds (\%).
The last two controls come from the same batch, which differs from the batch used for the stepwise preparation control in the main table.
We report them separately.}
\label{tab:historical}\setlength{\tabcolsep}{7pt}
\begin{adjustbox}{max width=\linewidth}
\begin{tabular}{lcccc}
\toprule
Control variant & H1 success & H2 success & H1 $\mathcal{L}_J$ & H2 $\mathcal{L}_J$\\
\midrule
Relative-gain control & $83.33\pm1.80$ & $76.77\pm3.50$ & 2.718 & 3.206\\
Positive-response control (batch A) & $83.33\pm1.80$ & $77.78\pm1.75$ & 2.718 & 3.062\\
Frozen-suffix control (batch A) & $78.13\pm0.00$ & $77.78\pm4.63$ & 3.213 & 2.997\\
\bottomrule
\end{tabular}
\end{adjustbox}
\end{table*}

Adding the positive response requirement to the relative-gain control increased the H2 success rate by 1.01 percentage points and left H1 unchanged.
This supports explicitly checking for a positive response to the action itself.
Within this batch, reoptimizing the suffix yielded 5 more successes on H1 than freezing it, with no change on H2.
Error metrics, however, did not improve consistently across splits.
Independent tests toggling individual modules, repeated trials with multiple training seeds, and new blind-test tasks have yet to be conducted and are therefore omitted from the table.

\subsection{Failure case and limitations}
\begin{figure*}[t]
\centering
\IfFileExists{figures/pusht_counterexample.png}{%
  \includegraphics[width=.80\textwidth]{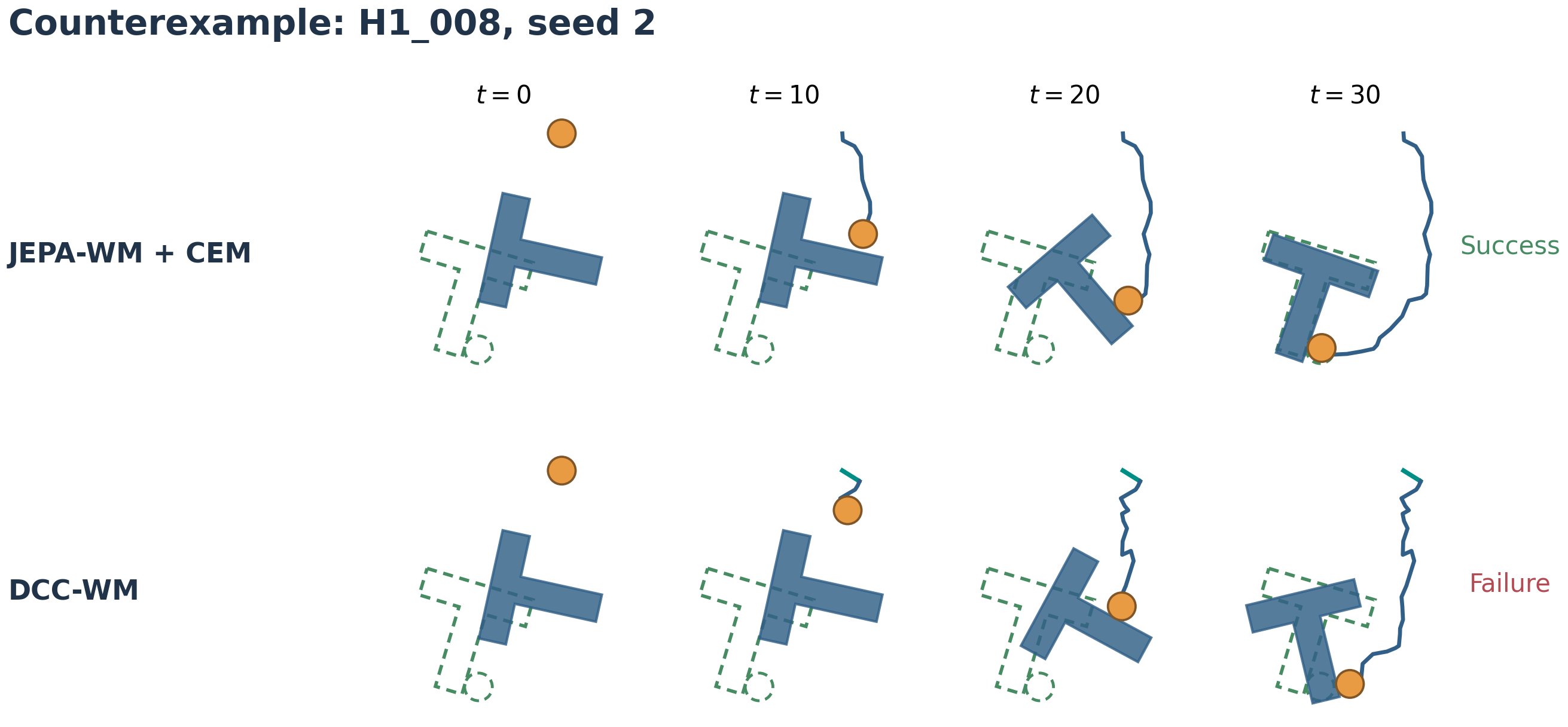}%
}{}
\caption{\textbf{Failure case for \texttt{H1\_008} (seed 2).} JEPA-WM+CEM succeeded and DCC-WM failed on the same task.
The trajectories come directly from archived recordings and were not synthetically generated.
This case shows that preparation and feedback do not guarantee better performance than other models on every instance.
No single success or failure represents overall statistical performance.}
\label{fig:counterexample}
\end{figure*}

\bibliographystyle{elsarticle-num}
\bibliography{references}

\end{document}